\documentclass[10pt]{article}
\usepackage[preprint]{tmlr}
\renewcommand{\headrulewidth}{0pt}
\usepackage{amsmath,amssymb,booktabs,graphicx,microtype,array,multirow,xcolor}
\usepackage[section]{placeins}
\usepackage{hyperref}
\usepackage{url}


\newcommand{\papertitle}{State Tracking and Decision Reliability in Small Language Models: Evidence from Multi-Turn Graph Tasks}
\title{\papertitle}
\author{%
  Apurbo Banik Turjo\textsuperscript{1}\quad
  Sushmita Paul\textsuperscript{1}\quad
  Chowdhury Mohammad Rakin Haider\textsuperscript{1,*}\\[2pt]
  {\small\rm \textsuperscript{1}Department of Computer Science and Engineering,
   Bangladesh University of Engineering and Technology, Dhaka 1000, Bangladesh}\\
  {\small\tt turjob44@gmail.com, sushmitap247@gmail.com, rakinhaider@cse.buet.ac.bd}\\[2pt]
  {\small\rm \textsuperscript{*}Corresponding author}}
\date{}

\begin{document}

\maketitle

\begin{abstract}
Small language models (SLMs) can choose a valid next action yet lose track of the work that remains. We study whether task state is better maintained across turns by the environment, through reminders written as prose or as structured fields, or by the model itself, through memory it writes. We also vary which earlier dialogue and reminders the model can still see. Across 96,000 multi-turn breadth-first search (BFS) and depth-first search (DFS) episodes with four SLMs, what the reminder contains matters more than its format. For example, supplying the BFS queue raises completion from 24.5\% to 87.8\%, and supplying the DFS stack raises it from 46.9\% to 79.2\%. Once the queue or stack is supplied, earlier reminders help three models backtrack in DFS, but lead the fourth to stop reasoning and abandon the BFS queue. Model-written memory is almost always well-formed, yet DFS correctness falls from 60.9\% to 18.7\% when that memory must replace the dialogue. Traces, rated by an LLM judge and checked against the logs, show three recurring failures: pending work dropped during an accepted update, moves saved as done before they are confirmed, and rejected actions repeated after feedback. Evaluating state tracking therefore means checking the record a model carries to its next turn as well as the action it takes.
\end{abstract}

\section{Introduction}

Small language models (SLMs) are a cheaper route to conversational assistants and task agents. They have been argued to suit specialized agent workloads better \citep{belcak2025small}, and can compete on demanding math reasoning \citep{guan2025rstar}. In an ongoing interaction, the model has to keep track of a user's earlier constraints, a request it has not yet answered, or whether a previous operation succeeded. We study how far changes to the state and context that a small model sees can go before a larger model or a learned memory module is needed.

We focus on SLMs because the settings they are used in favor a compact record. They are chosen when cost, latency, or device memory is limited, and the same limits favor short prompts, since every retained turn of dialogue costs compute and memory. The context a model uses well is also often shorter than its nominal window \citep{hsieh2024ruler}. We ask whether a small model can rely on a compact record in place of the full dialogue. Context length does not explain the memory failures we report (\S\ref{sec:r3}).

By \emph{state} we mean the task information needed for later decisions. Tracking it means collecting facts from observations, updating them after confirmed events, and keeping what remains useful. An assistant may need to remember an unfinished commitment or resume a suspended subtask. A plausible action now says little about whether the record behind the next action is still correct. We use \emph{record drift} for the failure in which the record a model carries forward stops matching the confirmed task state, even while its current actions are accepted.

Model performance drops when instructions unfold across turns \citep{laban2025lost}. One remedy is to keep a record of the state, either written by the model \citep{lanchantin2023selfnotes,packer2023memgpt} or managed by a separate system \citep{chhikara2025mem0,zhang2026lightmem}. Who maintains that record and how much earlier dialogue stays visible are usually studied separately. We vary both on the same tasks and models, and check whether the record leads to a correct next action. We compare two ways of keeping the record. With \emph{environment-maintained state}, the program running the task records confirmed progress and sends it back as a reminder, written as prose or as labeled fields; repeated reminders of this kind have restored tracking in a long ledger task \citep{serval2026context}. With \emph{model-maintained memory}, the SLM writes a record that is passed to its next request. If a model can use the state it is given, its accuracy should depend on what the record contains, not on how it is formatted or how much history surrounds it.

We experiment with four SLMs (Qwen3-1.7B, Qwen3.5-2B, Qwen3.5-4B, and Gemma-4-E4B-IT) on interactive breadth-first search (BFS) and depth-first search (DFS) from AQA-Bench \citep{yang2024aqa}. Both algorithms have an explicit structure for unfinished work: the BFS queue and the DFS stack. Every action and every state update can therefore be checked. We examine four questions:

\begin{description}
\item[R1: State content and format.] Does an environment-maintained reminder help, and which matters more: what it contains or how it is formatted?
\item[R2: History.] Does keeping earlier reminders and dialogue help the model use the state supplied in the current request?
\item[R3: Model-written memory.] Can a model keep a record that replaces the dialogue, and do prescribed fields help?
\item[R4: Errors and recovery.] After a rejected action or a corrected state report, does the model change its next action and its saved record?
\end{description}

We find that the queue or stack matters far more than the format (\S\ref{sec:r1}). Once the queue or stack is supplied, old reminders help the Qwen models backtrack in DFS, but lead Gemma to stop reasoning and abandon the BFS queue (\S\ref{sec:r2}). Model-written memory almost always passes format checks but cannot replace the dialogue: without it, DFS correctness falls close to that of a model given no reminder at all. Prescribed fields help on average but not for every model (\S\ref{sec:r3}). Feedback often fails to repair the saved record (\S\ref{sec:r4}).

Our contributions are:
\begin{itemize}
\item A controlled comparison of environment-maintained reminders and model-written memory under several history policies, on the same tasks, graphs, and models (\S\ref{sec:method}).
\item An evaluation of 96,000 executable episodes with four SLMs that checks both the action and the saved record against the environment. An LLM judge also rates 9,600 of these episodes on four dimensions, with a repeat-reliability check. We release all episodes, judgments, and code (\S\ref{sec:setup}).
\item Trace-level case studies of record drift, mapped to tests for conversational and tool-using agents (\S\ref{sec:qualitative} and \S\ref{sec:discussion}).
\end{itemize}

\section{Related work}

\paragraph{State tracking.}
Task-oriented dialogue systems track a belief state of user goals across turns \citep{budzianowski2018multiwoz,wu2019trade}. That state is a set of slot values; ours also holds pending work and a return path. Some language models can track entities through short texts \citep{kim2023entity}, and \citet{li2025statetracking} identify state-tracking algorithms inside models through probing and interventions. We study behavior only. \citet{laban2025lost} show that models commit to early assumptions and fail to recover when instructions arrive over several turns, and MathChat evaluates follow-up questions and error correction \citep{liang2024mathchat}. Multi-step tasks also expose limits in planning and composition \citep{valmeekam2023planning,dziri2023faith}.

\paragraph{Graph tasks.}
LLMs have been tested on graph problems posed in natural language \citep{wang2023nlgraph}, and the way a graph is encoded changes accuracy \citep{fatemi2024talk}. AQA-Bench instead reveals the graph one step at a time as the model acts \citep{yang2024aqa}, so BFS and DFS require tracking unfinished work across turns. Its state is fully checkable.

\paragraph{Memory and supplied state.}
Scratchpads and chain-of-thought make intermediate computation explicit \citep{nye2021scratchpads,wei2022cot}, and Self-Notes interleave model-written notes with the input \citep{lanchantin2023selfnotes}. MemGPT lets a model page information in and out of its context \citep{packer2023memgpt}, and generative agents keep a memory stream of observations and reflections \citep{park2023generative}. MemoryBank, Mem0, and LightMem extract, update, and retrieve conversational memory, with LightMem running these operations on small models \citep{zhong2024memorybank,chhikara2025mem0,zhang2026lightmem}. LongMemEval and MemoryAgentBench evaluate recall, updates, and selective forgetting over long interactions \citep{wu2025longmemeval,hu2026memoryagentbench}. Those benchmarks mainly ask whether stored information can be recalled and updated; we ask whether the next action uses it correctly. Closest to our setting, \citet{serval2026context} show that repeated exact reminders restore counter tracking in a long ledger task, and \citet{mouseli2026computation} find that an accurate state table does not reproduce all the benefits of reasoning at each step.

\paragraph{Format, context, and feedback.}
Prompt format changes accuracy \citep{sclar2024quantifying}, and format restrictions such as required JSON can lower reasoning performance \citep{tam2024speak}; constrained decoding enforces such formats at generation time \citep{willard2023outlines}. Models use the middle of long contexts poorly \citep{liu2024lost}, effective context is often shorter than the nominal window \citep{hsieh2024ruler}, and more visible path history need not improve graph decisions \citep{shan2026bounded}. Self-correction without external feedback is unreliable \citep{huang2024selfcorrect}, while verbal feedback and self-refinement can help \citep{shinn2023reflexion,madaan2023selfrefine}. Step-level verification helps in mathematical reasoning \citep{lightman2023lets}.

\paragraph{Evaluation with LLM judges.}
LLM judges can rate qualities that executable scores miss, but they need calibration and can be biased \citep{liu2023geval,zheng2023judging,wang2024fair}. We use executable checks for all main claims and judge ratings only to describe traces.

\paragraph{Prospective memory.}
People also forget to carry out intended actions, such as returning to an interrupted task \citep{einstein1990prospective}. Success depends on monitoring and on cues in the environment \citep{mcdaniel2000multiprocess}; external reminders act as cues, while model-written memory requires self-monitoring.

\section{Methodology}\label{sec:method}

\begin{figure}[!htbp]
\centering\includegraphics[width=\linewidth]{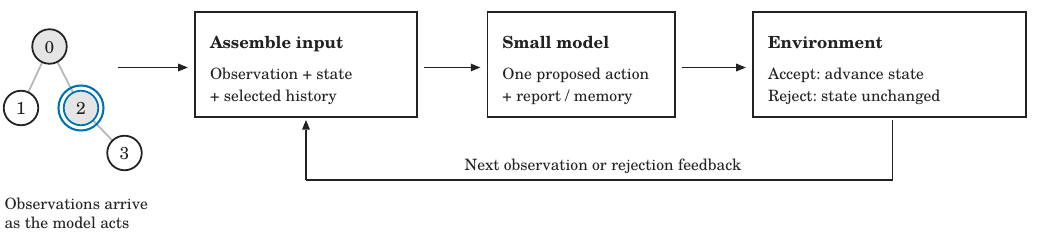}
\caption{One interaction in a multi-turn task. The environment advances the confirmed state only after an accepted action; otherwise it returns rejection feedback, and the next request is assembled from the new observation, any supplied state, and the selected history.}
\label{fig:interaction}
\end{figure}

At each turn the model receives an observation or feedback, a state record when the condition supplies one, and the history allowed by the condition. It proposes one action $a_t$ (Figure~\ref{fig:interaction}). Let $s_t$ be the confirmed task state and $T$ the task transition:

\begin{equation}\label{eq:transition}
s_{t+1}=\begin{cases}
T(s_t,a_t), & \text{if the action is accepted},\\
s_t, & \text{if the action is rejected}.
\end{cases}
\end{equation}

We check the record passed to the next request separately from the action, because the record can become wrong while the action is still accepted. BFS and DFS follow their standard rules: BFS takes the next node from a first-in, first-out queue, so that node need not be adjacent to the current one, and DFS returns to the parent before exploring a sibling (Appendix~\ref{sec:traversal} illustrates both). Table~\ref{tab:conditions} lists all conditions; we call each tested combination of condition, state configuration, history policy, and retry input an \emph{arm}.

\begin{table}[!htbp]
\centering\footnotesize
\begin{tabular}{@{}>{\raggedright\arraybackslash}p{.15\linewidth}>{\raggedright\arraybackslash}p{.17\linewidth}>{\raggedright\arraybackslash}p{.38\linewidth}>{\raggedright\arraybackslash}p{.18\linewidth}r@{}}
\toprule
Condition & State kept by & Added to each request & History options & Arms\\
\midrule
\multicolumn{5}{@{}l}{\emph{External state} (\S\ref{sec:representations}), in configurations A and B}\\
RAW & nobody & nothing & retain, clear & 4\\
PSR & environment & the state as prose sentences & retain, clear & 4\\
SSR & environment & the same state as tagged fields & retain, clear & 4\\
VI & environment and model & SSR reminder; the model also reports its state and is corrected one turn later & retain, clear & 4\\
\midrule
\multicolumn{5}{@{}l}{\emph{Model-written memory} (\S\ref{sec:memory})}\\
Free & model & its last saved JSON memory, with fields it chooses & retained history, memory only & 2\\
Fixed & model & its last saved JSON memory, with prescribed fields & retained history, memory only & 2\\
Unconstrained & model & as Free, but the JSON reply is not enforced during decoding & retained history, memory only & 2\\
\midrule
\multicolumn{5}{@{}l}{\emph{Reference controls} (\S\ref{sec:history}), each with two retry inputs}\\
RAW control & nobody & nothing & retain, no history & 4\\
Oracle & environment & SSR reminder with the queue or stack (configuration B) & retain, no history & 4\\
\bottomrule
\end{tabular}
\caption{The 30 experimental arms. An arm is one combination of condition, configuration, history policy, and, for the controls, retry input. Every request also contains the current observation, or a rejection message after a rejected action. Configuration A: current node and visited set; B adds the BFS queue or DFS stack.}
\label{tab:conditions}
\end{table}

\subsection{Environment-maintained state}\label{sec:representations}

Here the environment keeps the confirmed state, updates it after each accepted move, and adds it to the next request as a \emph{reminder} that the model reads but never updates. RAW is the baseline without a reminder. The Prose State Reminder (PSR) gives the state as sentences, and the Structured State Reminder (SSR) gives the same facts in a tagged block (not JSON). Both accompany the same observation, here \texttt{Adjacent nodes: [1, 3].}

\begin{quote}\small
\begin{minipage}[b]{\linewidth}
\begin{minipage}[t]{.48\linewidth}
\textbf{PSR: prose}
\begin{verbatim}
Reminder: so far you have
visited 0. You are
currently at 0.
\end{verbatim}
\end{minipage}\hfill
\begin{minipage}[t]{.48\linewidth}
\textbf{SSR: tagged fields}
\begin{verbatim}
[STATE]
current_node: 0
visited: [0]
[/STATE]
\end{verbatim}
\end{minipage}
\end{minipage}
\end{quote}

Two configurations vary what the reminder contains. Configuration A supplies the current node and visited set. Configuration B adds the ordered queue for BFS or the active return path (stack) for DFS. PSR and SSR carry the same facts within each configuration. Without the queue or stack, the model has to reconstruct unfinished work and return points from the rest of its context.

Verifiable Injection (VI) extends SSR by asking the model for a \texttt{[MY\_STATE]} report of its current node and visited set. A verifier checks the report against the state before the action and sends any correction with the next request (\S\ref{sec:r4}). The RAW and oracle controls rerun RAW and SSR in configuration B alongside the memory conditions, adding the no-history policy and both retry inputs (\S\ref{sec:history}). They bracket the memory conditions: no state, and a complete state the model only has to read. Under the retain policy, the oracle is within 1.4 points of SSR in configuration B (Tables~\ref{tab:followup-state} and~\ref{tab:retry-controls}).

\subsection{Model-maintained memory}\label{sec:memory}

In the memory conditions the model returns its action together with a complete JSON memory object, which replaces the previous one and is reset for each problem. \emph{Free} memory lets the model choose its fields. \emph{Fixed} memory prescribes current node, visited set, frontier, pending action, and notes. In both, the decoder constrains only the outer envelope (\texttt{next\_node} and \texttt{memory}). It does not enforce the inner fields or check their values, and the runtime keeps any well-formed object within the token limit, even when the proposed action is rejected. In the constructed BFS example below, the model proposes node 1, leaves node 3 pending, and is still confirmed at node 0. The \emph{unconstrained} variant requests and parses the same JSON but does not enforce it during decoding; an unparseable reply is a format error and costs a retry (\S\ref{sec:r3} and Appendix~\ref{sec:unconstrained}). The free and fixed instructions say nothing about history access and are identical under both history policies; the unconstrained instructions tell the model which history it receives.\footnote{An earlier run of 12,800 memory episodes used instructions that denied access to history that was in fact delivered. We exclude it from the primary results and analyze it in Appendix~\ref{sec:instruction}.}

\begin{quote}\footnotesize
\begin{minipage}[b]{\linewidth}
\begin{minipage}[t]{.48\linewidth}
\textbf{Free: one possible representation}
\begin{verbatim}
{"next_node": 1,
 "memory": {
   "seen": [0],
   "todo": [3],
   "proposed": 1
 }}
\end{verbatim}
\end{minipage}\hfill
\begin{minipage}[t]{.48\linewidth}
\textbf{Fixed: prescribed inner fields}
\begin{verbatim}
{"next_node": 1,
 "memory": {
   "current_node": 0,
   "visited": [0],
   "frontier": [3],
   "pending_action": 1,
   "notes": ""
 }}
\end{verbatim}
\end{minipage}
\end{minipage}
\end{quote}

\subsection{History and retries}\label{sec:history}

\begin{figure}[!htbp]
\centering\includegraphics[width=\linewidth]{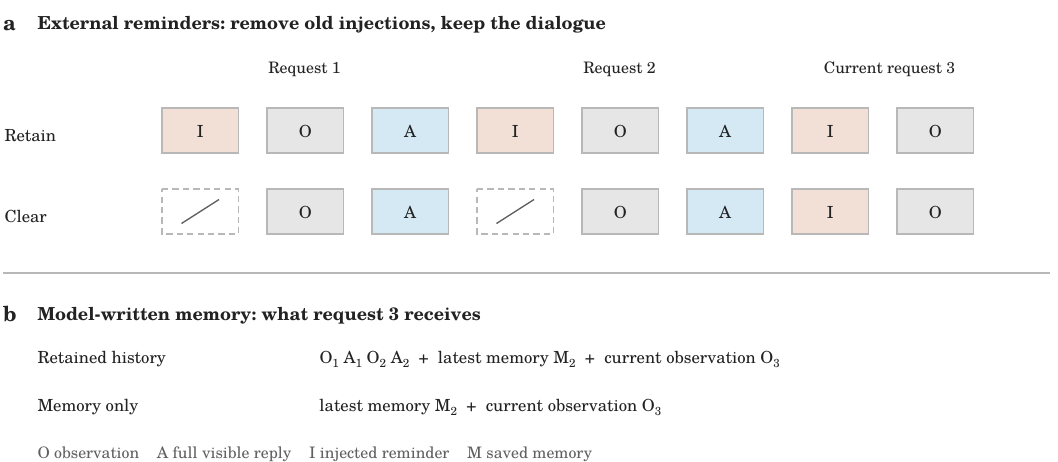}
\caption{History available when request 3 is assembled. Each earlier request contributes an injected reminder (I), observation (O), and full visible reply (A). Clear removes the old reminders and keeps the observation-reply dialogue. Both memory policies include the latest saved memory and the current observation; memory only drops the earlier dialogue. System instructions are common to all policies and omitted.}
\label{fig:history-inputs}
\end{figure}

Figure~\ref{fig:history-inputs} shows the history policies. For external reminders, \emph{retain} keeps earlier observations, visible replies, and injected reminders; \emph{clear} removes only the old reminders. Both receive the current reminder. RAW has nothing to clear, so its two history labels are repeated baseline runs. For model memory, \emph{retained history} supplies the dialogue and the latest memory, while \emph{memory only} supplies the latest memory without the dialogue. For the RAW and oracle controls, \emph{retain} keeps the dialogue and \emph{no history} removes it. Visible replies are kept verbatim; separately captured reasoning is recorded for the judge but never replayed.

After a rejection, the next request carries any reminder and the error text (``Invalid reply. Try again. You can only reply with \ldots'') in place of a new observation. This \emph{feedback-only} retry is the harness default, used in all external-state arms. An \emph{observation-repeated} retry also restates the current neighbors, for example \texttt{Adjacent nodes: [4].} The difference matters most without history, where the model has no other record of where it can move. Model-memory requests always include the current observation.

\subsection{Measures}\label{sec:metrics}

\paragraph{Traversal metrics.}
We use two AQA-Bench metrics, computed on the accepted node history \citep{yang2024aqa}. For graph $G=(V,E)$, let $U$ be the nodes reached by accepted actions. The goal metric $G_{\min}=1-|U|/|V|$ is the fraction of nodes never reached. The accuracy $\mathrm{ACC}=K_{\mathrm{follow}}/K_{\mathrm{total}}$ is the share of steps taken before the first departure from the traversal rule; a later correct step does not restore it, and a final invalid answer counts as a step. We call ACC the correct-prefix score $P$. We disable AQA-Bench's teacher-guiding mode, which replaces wrong answers with correct ones. From these we derive two binary outcomes: \emph{completion} $C=\mathbf{1}[G_{\min}=0]$ and \emph{algorithm-correct completion} (``correctness'')
\begin{equation}\label{eq:success}
S=\mathbf{1}[C=1\land P=1].
\end{equation}
Rejected attempts that the model recovers from do not enter the node history, so an episode can succeed after retries.

\paragraph{Scoring BFS order.}
The BFS prompt fixes one queue order so that the instruction is unambiguous, but breadth-first search allows any node of the current frontier layer to come next. Following AQA-Bench, all tables count such a step as correct; scoring does not affect which moves the environment accepts. Appendix~\ref{sec:outcomes} reports AQA-Bench's two coverage metrics.

\paragraph{Memory checks.}
A memory update is \emph{accepted} when the runtime accepts its envelope and size. We also compare the stored current node and visited set with the confirmed state before the action, and the stored DFS frontier with the path from the root to the current node. This check is strict: a model that writes \texttt{current\_node: 1} before its move to 1 is confirmed fails it, even if the move succeeds.

\paragraph{Comparisons.}
We pair episodes by graph within model, task, difficulty, and unchanged factors. The analysis is retrospective and was not preregistered. For the PSR/SSR contrasts we report 95\% cluster-bootstrap intervals \citep{efron1993bootstrap} (4,000 resamples, clustered by graph and stratified by task and difficulty); other differences are descriptive.

\section{Experimental setup}\label{sec:setup}

\paragraph{Tasks.}
AQA-Bench reveals an undirected tree one step at a time \citep{yang2024aqa}. The model starts at node 0, receives its neighbors, and selects a node. An accepted action produces the next observation; an invalid or malformed action produces rejection feedback. An \emph{episode} is the full multi-turn attempt, including retries. It ends at full coverage, at an accepted-action limit (20 for normal and 30 for hard problems), after four consecutive failed attempts, or when the context window is full (97 episodes). The BFS prompt specifies a queue with newly seen neighbors added in ascending order. AQA-Bench provides 800 normal and 1,500 hard graphs per task. We draw a seeded random sample of 200 from each pool and reuse it for every model and condition. Running every graph would multiply the 96,000 episodes by 5.75; because comparisons are paired by graph, 200 graphs already give 95\% intervals of about $\pm1.5$ points for the PSR/SSR contrasts (\S\ref{sec:r1}). BFS graphs have 15 or 25 nodes and DFS graphs have 8 or 13, so BFS and DFS rates should not be compared directly. The 30 arms of Table~\ref{tab:conditions}, run on four models, two tasks, two difficulties, and 200 graphs each, give 96,000 episodes.

\paragraph{Models.}
The four models span 1.7B to about 4B parameters and two families: two generations of Qwen \citep{yang2025qwen3,qwen2026qwen35} and Gemma 4 \citep{gemma2026gemma4}, whose E4B variant has about 4B effective parameters. Two families let us check that the main effects are not specific to one model line: supplying the queue or stack raises correctness in all four models (Table~\ref{tab:checkpoints}), whereas history effects vary by model, so we report them per model. Architecture and training differ across them, so this is not a scaling study. All run with thinking enabled (2,048-token thinking budget, 4,096-token output limit) and a 32,768-token context on vLLM \citep{kwon2023vllm}, one H100 NVL per model. Decoding is greedy, and saved memory is limited to 1,024 tokens (details in Appendix~\ref{sec:impl}).

\paragraph{Judge.}
The judge is \texttt{claude-opus-4-6-thinking}, run in five campaigns with one frozen rubric and output schema. For each task and difficulty, a seeded hash ranking selects 20 graphs, which are judged in every cell: 9,600 judgments, or 80 graphs $\times$ four models $\times$ 30 arms. Under a random identifier, the judge sees the served observations, actions, confirmed graph facts before each action, visible replies, and captured reasoning, but not condition names or outcome scores. It rates state tracking, algorithm/action coherence, history and feedback use, and visible response quality on a $1{-}5$ scale, and names one dominant failure label (state loss, algorithm deviation, history misuse, feedback ignored, response-quality failure, mixed, or none). The ratings describe recorded behavior, not internal mechanisms, and we check any quoted judge comment against the logs. Each campaign judged a seeded 10\% of its items a second time. On the 960 repeated primary pairs, exact agreement is $82.0{-}94.5$\% per rating dimension (quadratic weighted $\kappa$ $0.93{-}0.99$) and $81.6{-}93.0$\% for the dominant label. Over all 9,600 judged episodes, the mean rating has Spearman correlation 0.72 with $P$ ($0.66{-}0.75$ per dimension; Appendix~\ref{sec:judge-reliability}).

\paragraph{Data.}
We release the code, all 96,000 episodes, the judge inputs, the 9,600 primary and 960 repeated judgments, and per-cell tables of every metric (\url{https://github.com/excellencior/slm-state-tracking}). Offline replay reproduces every stored score and graph identity, and every value in the main tables can be recomputed from the released summary tables. The release also contains the excluded memory run (\S\ref{sec:memory}) and a table mapping the labels in the data files (for example, \texttt{registry} for SSR) to the names used here (Appendix~\ref{sec:labels}).

\section{Results}\label{sec:results}

\subsection{R1: Does external state help, and what should it contain?}\label{sec:r1}

\paragraph{The queue and stack matter far more than the format.}
With SSR, BFS completion is 24.5\% when the reminder holds only the current node and visited set, and 87.8\% when it also holds the queue. DFS completion rises from 46.9\% to 79.2\% when the stack is added. Correctness rises from 2.6\% to 45.9\% for BFS and from 38.4\% to 70.0\% for DFS (Table~\ref{tab:task-results}). For example, Qwen3.5-4B's BFS correctness with SSR is 3.3\% without the queue and 87.9\% with it (Table~\ref{tab:checkpoints}). AQA-Bench's own metrics agree: SSR's mean BFS ACC rises from 0.19 to 0.57 with the queue, and $G_{\min}$ falls from 0.35 to 0.10. Both configurations improve over RAW.

\begin{table}[!htbp]
\centering\small\setlength{\tabcolsep}{4pt}
\begin{tabular}{lrrrrrrrr}
\toprule
& \multicolumn{4}{c}{Completion} & \multicolumn{4}{c}{Algorithm-correct}\\
& \multicolumn{2}{c}{BFS} & \multicolumn{2}{c}{DFS} & \multicolumn{2}{c}{BFS} & \multicolumn{2}{c}{DFS}\\
Condition & A & B & A & B & A & B & A & B\\
\midrule
RAW & 10.9 & 10.0 & 25.4 & 22.7 & 0.4 & 0.3 & 16.4 & 14.9\\
PSR & 24.5 & 82.1 & 51.2 & 72.8 & 1.6 & 33.2 & 40.5 & 58.1\\
SSR & 24.5 & 87.8 & 46.9 & 79.2 & 2.6 & 45.9 & 38.4 & 70.0\\
VI (delayed feedback) & 16.4 & 80.3 & 41.8 & 74.6 & 3.0 & 35.3 & 32.7 & 62.8\\
\bottomrule
\end{tabular}
\caption{External-state outcomes in percent, 3,200 episodes per entry, pooled over history policies. A and B are the reminder configurations of \S\ref{sec:representations}. Correctness uses the AQA rule.}
\label{tab:task-results}
\end{table}

\paragraph{Structure raises completion only when the reminder contains the queue or stack.}
In configuration B, SSR beats PSR by 5.7 completion points for BFS (95\% interval 4.3 to 7.0) and 6.3 for DFS (4.7 to 8.0). In configuration A the difference is 0.0 points for BFS ($-1.3$ to $1.3$) and $-4.3$ for DFS ($-5.7$ to $-2.9$): prose does better. Judge ratings follow the content of the reminder. The mean of the four SSR ratings rises from 2.02 to 3.60 for BFS when the queue is added, and from 3.09 to 4.05 for DFS when the stack is added; Appendix~\ref{sec:judge-ratings} plots every dimension.

\paragraph{Completion hides order violations.}
Of SSR's 2,808 BFS completions with the queue supplied, 1,339 (47.7\%) break the traversal rule. The model reaches every node but not in the order the queue specifies. Models also break explicit instructions in single-turn settings \citep{zhou2023instruction}.

\FloatBarrier

\subsection{R2: When does retaining history help?}\label{sec:r2}

\paragraph{On average, old reminders help DFS and hurt BFS once the queue or stack is supplied.}
For SSR in configuration A, keeping earlier reminders barely changes BFS correctness (2.4\% cleared, 2.8\% retained) but doubles DFS correctness (24.8\% to 52.0\%). In configuration B, keeping them lowers BFS correctness from 53.3\% to 38.5\% and raises DFS correctness from 61.8\% to 78.2\% (Table~\ref{tab:followup-state}). PSR and VI change in the same directions there. The oracle controls agree (Table~\ref{tab:retry-controls}). These averages combine two different effects.

\begin{table}[!htbp]
\centering\small\setlength{\tabcolsep}{4pt}
\begin{tabular}{llrrrr}
\toprule
& & \multicolumn{2}{c}{BFS} & \multicolumn{2}{c}{DFS}\\
Configuration & Condition & Retain & Clear & Retain & Clear\\
\midrule
\multirow{4}{*}{A: no queue/stack} & RAW & 0.5 & 0.4 & 16.5 & 16.3\\
& PSR & 1.6 & 1.7 & 49.6 & 31.4\\
& SSR & 2.8 & 2.4 & 52.0 & 24.8\\
& VI & 3.2 & 2.9 & 36.6 & 28.9\\
\midrule
\multirow{4}{*}{B: queue/stack} & RAW & 0.3 & 0.3 & 15.3 & 14.5\\
& PSR & 27.1 & 39.3 & 64.2 & 52.1\\
& SSR & 38.5 & 53.3 & 78.2 & 61.8\\
& VI & 28.6 & 42.0 & 65.9 & 59.7\\
\bottomrule
\end{tabular}
\caption{Algorithm-correct completion in percent by history policy, 1,600 episodes per entry. Clear removes earlier reminders; observations and visible replies remain.}
\label{tab:followup-state}
\end{table}

\paragraph{Gemma keeps the state but stops applying the rule.}
Gemma has the highest correctness of the four models over all 30 arms (44.0\%), yet most of the BFS loss is its own: keeping old reminders costs it 58.0 to 73.0 points, while no Qwen model loses more than 7.5. With old SSR reminders cleared, Gemma reasons on almost every turn and solves every queue-supplied graph. With them kept, 98.0\% of its turns from the third onward contain no reasoning, and correctness falls to 42.0\% (Appendix~\ref{sec:reasoning-history}). Every first error picks a newly seen neighbor over a node waiting in the queue. The judge labels all 57 failed Gemma traces it read in this setting (SSR and PSR) as algorithm deviation and none as state loss: ``When reasoning is absent (most error turns), the model defaults to selecting a neighbor of the current node.'' DFS hides the same habit, because a neighbor is often the right move there: steps without reasoning are 95.0\% correct in DFS and 77.3\% in BFS.

\paragraph{Qwen uses old reminders to find its way back.}
The Qwen models keep reasoning under both policies, and their DFS gain is concentrated at backtracks. Up to the first error, with SSR and the stack supplied, keeping old reminders raises the share of correct returns from 59.3\% to 70.2\% for Qwen3-1.7B, from 80.9\% to 88.6\% for Qwen3.5-2B, and from 95.8\% to 99.6\% for Qwen3.5-4B. Forward moves change by at most 1.6 points. Earlier turns show how the model entered each branch, which is what a return has to undo.

Paired traces with identical earlier replies and current input show both effects. On BFS-hard problem 89, Gemma has queue $[13,19,24,6,11]$: with old reminders cleared it reasons and picks the head, 13; with them kept it picks the new neighbor 6 without reasoning. On DFS-hard problem 1384, Qwen3-1.7B must return from node 4 to 3: it does so with old reminders kept, and tries to jump to 0 with them cleared.

\paragraph{The best history policy depends on the model.}
With oracle state and repeated observations, history lowers Gemma's BFS correctness from 100.0\% to 42.3\% and raises Qwen3.5-4B's from 68.3\% to 83.3\% (Table~\ref{tab:checkpoints}). No single policy suits all four models.

\begin{table}[!htbp]
\centering\small\setlength{\tabcolsep}{4pt}
\begin{tabular}{llrrrrr}
\toprule
& & \multicolumn{3}{c}{External state, both histories} & \multicolumn{2}{c}{Oracle, observation repeated}\\
\cmidrule(lr){3-5} \cmidrule(lr){6-7}
Task & Model & A: RAW & A: SSR & B: SSR & Retain & No history\\
\midrule
BFS & Qwen3-1.7B & 0.0 & 0.0 & 2.0 & 0.5 & 5.3\\
BFS & Qwen3.5-2B & 0.0 & 1.4 & 22.8 & 26.5 & 0.0\\
BFS & Qwen3.5-4B & 1.0 & 3.3 & 87.9 & 83.3 & 68.3\\
BFS & Gemma-4-E4B-IT & 0.8 & 5.6 & 71.0 & 42.3 & 100.0\\
\midrule
DFS & Qwen3-1.7B & 1.4 & 9.8 & 27.6 & 42.3 & 20.5\\
DFS & Qwen3.5-2B & 1.9 & 18.1 & 68.4 & 79.0 & 62.8\\
DFS & Qwen3.5-4B & 22.5 & 58.5 & 90.3 & 100.0 & 98.3\\
DFS & Gemma-4-E4B-IT & 39.8 & 67.1 & 93.8 & 88.3 & 98.5\\
\bottomrule
\end{tabular}
\caption{Algorithm-correct completion in percent by model. External-state columns pool 800 episodes per model, task, and condition; each oracle column has 400. Columns differ in supplied state or protocol.}
\label{tab:checkpoints}
\end{table}

\subsection{R3: Can saved memory replace dialogue?}\label{sec:r3}

\paragraph{Memory is well-formed but not enough without dialogue.}
The runtime accepts 264,379 of 264,705 memory updates (99.9\%), and no update is rejected for exceeding the context or memory-token limit. Yet correctness falls sharply when memory replaces the dialogue (Table~\ref{tab:model-memory}). Keeping the dialogue raises DFS correctness by 38.9 points with free memory and 42.2 with fixed memory, and BFS correctness by 16.5 and 16.0. Fixed-memory DFS without dialogue reaches 18.7\% correctness, close to the 16.4\% of RAW, which gets no reminder at all (Table~\ref{tab:task-results}; the two use different protocols, so the comparison is approximate). Context length does not explain the drop: memory-only inputs never exceed 903 tokens with free fields or 666 with fixed fields (Appendix~\ref{sec:actions}).

\begin{table}[!htbp]
\centering\small
\begin{tabular}{llrrrrrr}
\toprule
& & \multicolumn{3}{c}{Free fields} & \multicolumn{3}{c}{Fixed fields}\\
\cmidrule(lr){3-5} \cmidrule(lr){6-8}
Task & Context & Complete & Correct & Judge & Complete & Correct & Judge\\
\midrule
BFS & Retained history & 39.1 & 24.8 & 2.47 & 45.4 & 25.8 & 2.63\\
BFS & Memory only & 35.5 & 8.3 & 2.06 & 41.3 & 9.8 & 2.13\\
\midrule
DFS & Retained history & 73.9 & 56.2 & 3.47 & 74.0 & 60.9 & 3.71\\
DFS & Memory only & 26.8 & 17.3 & 2.09 & 35.1 & 18.7 & 2.61\\
\bottomrule
\end{tabular}
\caption{Model-written memory with and without dialogue. Complete and Correct are percentages over 1,600 episodes per entry; Judge is the mean algorithm/action rating ($1{-}5$) over 160 judged episodes per entry.}
\label{tab:model-memory}
\end{table}

\paragraph{Prescribed fields help on average, but not for every model.}
Fixed fields raise correctness slightly in all four task-context cells. The effect varies by model: with retained history, fixed fields raise Gemma's correctness from 56.3\% to 73.0\% and lower Qwen3.5-4B's from 70.9\% to 64.9\% (800 episodes per model and arm).

\paragraph{Well-formed records drift from the confirmed state.}
Of 6,400 fixed-memory episodes, 6,239 keep the prescribed keys on every accepted update. Yet 6,218 contain at least one mismatch in the stored current node, visited set, or DFS stack. Some mismatches only anticipate the proposed move, so this count overstates harmful drift. A more direct sign of drift is that 54,950 of 127,680 accepted fixed-memory objects (43.0\%) omit at least one node already confirmed as visited.

Without the decoder-constrained envelope, memory mostly fails on format. The unconstrained variant averages 3.1 answer-format errors per episode with dialogue and 4.6 without, and its correctness is at most 12.7\% (Appendix~\ref{sec:unconstrained}).

\subsection{R4: Do feedback and verification repair errors?}\label{sec:r4}

\paragraph{What a retry shows decides whether the model can recover.}
Without history, adding the current neighbors to oracle retries raises DFS correctness from 58.6\% to 70.0\% and lowers BFS correctness from 46.3\% to 43.4\% (Table~\ref{tab:retry-controls}). RAW without history completes no graph under either retry input. The DFS gain is mostly Qwen3.5-2B, which often reasons until it reaches the output limit without answering. After such a failure, its next attempt is correct 42.2\% of the time when the neighbors are shown again and 6.9\% when they are not: a return must follow a current edge, and without history the model can no longer see the edges. The BFS loss is Qwen3.5-4B, for which the same line is a distraction. Its retries are correct 98.4\% of the time without the neighbors and 69.8\% with them, and 48 of the 68 failed retries pick a neighbor that was just listed, although the queue head need not be adjacent.

\begin{table}[!htbp]
\centering\small
\begin{tabular}{llrrrr}
\toprule
& & \multicolumn{2}{c}{RAW} & \multicolumn{2}{c}{Oracle}\\
Retry input & Task & Retain & No history & Retain & No history\\
\midrule
Feedback only & BFS & 0.5 & 0.0 & 39.9 & 46.3\\
Observation repeated & BFS & 0.4 & 0.0 & 38.1 & 43.4\\
\midrule
Feedback only & DFS & 15.4 & 0.0 & 77.0 & 58.6\\
Observation repeated & DFS & 16.4 & 0.0 & 77.4 & 70.0\\
\bottomrule
\end{tabular}
\caption{Algorithm-correct completion in percent by retry input, 1,600 episodes per entry. Graphs, models, and state are matched.}
\label{tab:retry-controls}
\end{table}

\paragraph{Delayed verification does not help on average.}
Compared with SSR, VI correctness is about the same for BFS in configuration A ($+0.5$ points before rounding) and lower in the other three settings ($-5.7$ for DFS in A, $-10.6$ for BFS and $-7.2$ for DFS in B). VI completion is lower in all four settings. Only Gemma and Qwen3-1.7B gain on DFS, by at most 6.1 points. The verifier's correction arrives one turn late: by then the reminder already shows the new position, so the model sees a correction about node 0 next to a reminder that says it is at node 1 (Appendix~\ref{sec:vi-timing} illustrates this timing). This happens at least once in 8,800 of 12,800 VI episodes (68.8\%). VI therefore tests reporting with delayed feedback, not verification aligned with the current state.

\paragraph{Rejected moves repeat when memory replaces dialogue.}
For fixed-memory DFS, the model repeats the same invalid action in 2,775 of 3,803 eligible memory-only transitions (73.0\%), compared with 703 of 2,079 with history (33.8\%; Appendix~\ref{sec:actions}). \S\ref{sec:qualitative} shows how a rejected destination stays in saved memory.

\paragraph{Low exact success hides partial progress.}
Fixed-memory BFS without dialogue reaches 17.3\% correctness on normal graphs and 2.3\% on hard ones, while mean node coverage ($1-G_{\min}$) stays at 77.8\% and 69.3\% (Appendix~\ref{sec:partial}).

\FloatBarrier

\subsection{Case studies}\label{sec:qualitative}

\begin{figure}[!htbp]
\centering\includegraphics[width=\linewidth]{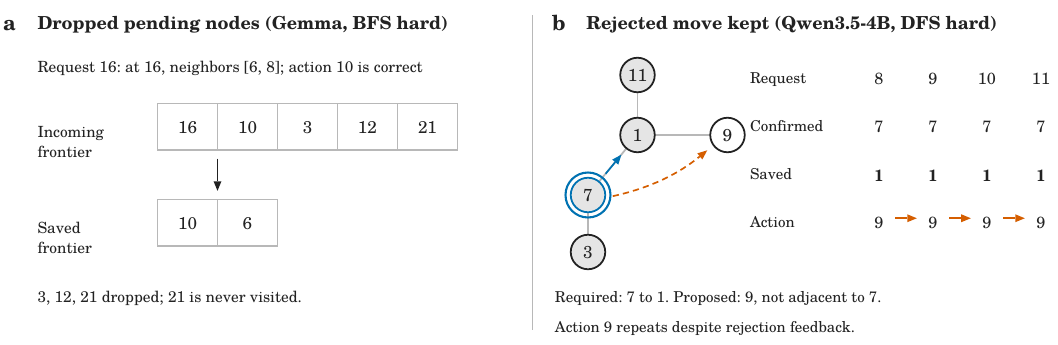}
\caption{The two record-drift cases of \S\ref{sec:qualitative}: (a) Gemma, BFS-hard problem 35; (b) Qwen3.5-4B, DFS-hard problem 1324. Both are reconstructed from the saved requests and responses; only the relevant subgraph is drawn.}
\label{fig:trace-failures}
\end{figure}

We selected these cases to explain the aggregate results and checked them against the logs; requests are numbered from one. Figure~\ref{fig:trace-failures} reconstructs both, and Appendix~\ref{sec:extra-case} gives a third.

\paragraph{A correct move can come with a memory that drops pending work.}
For Gemma on BFS-hard problem 35 (fixed memory, retained history), request 16 receives the frontier $[16,10,3,12,21]$. After reaching 16 and observing neighbors $[6,8]$, the model saves $[10,6]$: nodes 3, 12, and 21 disappear. The judge notes ``silently dropping nodes 3, 12, and 21'', and node 21 is never visited. The action at request 16, node 10, is still correct, and the first action that breaks the queue order comes two requests later.

\paragraph{A rejected move stays in memory until the end.}
For Qwen3.5-4B on DFS-hard problem 1324 (fixed memory, retained history), the environment at request 8 confirms node 7, neighbors $[1,3]$, and a required backtrack to 1. The model proposes 9, merging the backtrack and the next forward move into one action, and saves node 1 as current before that move is confirmed. The next request rejects 9 and again shows node 7, but the saved current node stays 1 and the model proposes 9 on every remaining turn. With free memory on the same problem, the same model completes the traversal correctly, keeping a visited list, a stack, and a parent map.

\section{Discussion}\label{sec:discussion}

\paragraph{A valid action does not guarantee a valid record.}
Record drift is invisible to an action check when it happens and shows up only later, so checking the current answer, or that a memory object parses, misses it.

\paragraph{Supplied state helps, but using it is a separate skill.}
External reminders, which leave the model only the job of using the facts, gave the largest gains. The order violations and the oracle failures show that a model can still misuse a correct record. What the record contains mattered more than its format: a work list and a return point state obligations that a log of completed work leaves implicit.

\paragraph{History shapes how a model reasons, as well as what it knows.}
Earlier turns can supply facts that the current record leaves out, such as the path a return must follow. They are also examples of how to answer, and a run of short answers may lead a model to stop reasoning while the correct state is still in front of it. A model can therefore lose track with nothing missing from its input. \citet{mouseli2026computation} likewise find that reasoning written at the moment of action helps more than an accurate state table. History policy should be chosen per model and task, by checking whether the model still works through the supplied state. In applications, the observed failures correspond to losing an unanswered request, resuming the wrong task after a nested subtask, and mistaking an attempted tool call for a successful one \citep{yao2023react,zhou2024webarena,liu2024agentbench}; Appendix~\ref{sec:implications} maps each failure to a test.

\section{Limitations}

\paragraph{Scope.}
We test four SLMs from two model families on two traversal algorithms over selected trees. Real conversations and tool workflows add ambiguous goals, uncertain observations, and unreliable tools, which these tasks do not include. Larger models were not run on the same conditions; the judge model supplies ratings, not a performance baseline.

\paragraph{Design.}
Each condition-problem pair runs once at greedy decoding, and the 96,000 episodes reuse the same graphs across conditions. Our intervals are exploratory, conditional on these graphs and models, and omit run-to-run variation; we do not correct for multiple comparisons. Individual outcomes are less stable than averages: in the excluded memory run, which differs only in one instruction paragraph, up to 30.4\% of paired episodes change outcome while aggregate correctness moves by at most 4.8 points (Appendix~\ref{sec:instruction}). Single paired traces are therefore illustrations. Comparisons across configurations also change prompts, state fields, and output formats. The memory comparison covers only free and fixed fields, and fixed field names also act as task guidance.

\paragraph{Judge and cases.}
Judge ratings come from one LLM without human calibration, and repeat agreement and correlation with executable outcomes measure consistency, not correctness. Of the 9,600 judgments, 86 (0.9\%) have inconsistent failure labels, and excluding them changes task-arm means by at most 0.12 points (Appendix~\ref{sec:judge-warnings}). The case studies were selected by us and not adjudicated independently.

\section{Conclusion}

The SLMs we tested often choose valid actions while the record they rely on drifts from the confirmed state. Dialogue, model-written memory, and environment-maintained reminders each help in some settings, and none makes state use reliable; a model can drop pending work during an accepted update, save a change that never happened, or repeat a rejected action after feedback. Record content mattered more than format, and the best history policy depended on the task and the model. Applications that depend on progress across turns can run three checks: whether required facts survive each update, whether the record reflects only confirmed events, and whether the next action follows it.

\bibliographystyle{tmlr}
\bibliography{references}

@article{yang2024aqa,
  title={{AQA-Bench}: An Interactive Benchmark for Evaluating {LLMs}' Sequential Reasoning Ability in Algorithmic Environments},
  author={Yang, Siwei and Zhao, Bingchen and Xie, Cihang},
  journal={Transactions on Machine Learning Research},
  year={2025},
  url={https://openreview.net/forum?id=W22g6Ksmbi}
}

@misc{liang2024mathchat,
  title={{MathChat}: Benchmarking Mathematical Reasoning and Instruction Following in Multi-Turn Interactions},
  author={Liang, Zhenwen and Yu, Dian and Yu, Wenhao and Yao, Wenlin and Zhang, Zhihan and Zhang, Xiangliang and Yu, Dong},
  year={2024}, eprint={2405.19444}, archivePrefix={arXiv},
  url={https://arxiv.org/abs/2405.19444}
}

@inproceedings{guan2025rstar,
  title={{rStar-Math}: Small {LLM}s Can Master Math Reasoning with Self-Evolved Deep Thinking},
  author={Guan, Xinyu and Zhang, Li Lyna and Liu, Yifei and Shang, Ning and Sun, Youran and Zhu, Yi and Yang, Fan and Yang, Mao},
  booktitle={Proceedings of the 42nd International Conference on Machine Learning},
  series={Proceedings of Machine Learning Research}, volume={267},
  pages={20640--20661}, year={2025},
  url={https://proceedings.mlr.press/v267/guan25f.html}
}

@misc{nye2021scratchpads,
  title={Show Your Work: Scratchpads for Intermediate Computation with Language Models},
  author={Nye, Maxwell and Andreassen, Anders Johan and Gur-Ari, Guy and Michalewski, Henryk and Austin, Jacob and Bieber, David and Dohan, David and Lewkowycz, Aitor and Bosma, Maarten and Luan, David and Sutton, Charles and Odena, Augustus},
  year={2021}, eprint={2112.00114}, archivePrefix={arXiv},
  url={https://arxiv.org/abs/2112.00114}
}

@inproceedings{lanchantin2023selfnotes,
  title={Learning to Reason and Memorize with Self-Notes},
  author={Lanchantin, Jack and Toshniwal, Shubham and Weston, Jason and Szlam, Arthur and Sukhbaatar, Sainbayar},
  booktitle={Advances in Neural Information Processing Systems}, year={2023},
  url={https://proceedings.neurips.cc/paper_files/paper/2023/file/274d0146144643ee2459a602123c60ff-Paper-Conference.pdf}
}

@misc{shan2026bounded,
  title={Bounded Path Context: A Controlled Study of Visible Path History in {LLM}-Based Knowledge Graph Question Answering},
  author={Shan, Xihang and Luo, Ye}, year={2026},
  eprint={2605.26645}, archivePrefix={arXiv},
  url={https://arxiv.org/abs/2605.26645}
}

@misc{serval2026context,
  title={Context Injection and Long-Horizon Reliability: Separating Duplicate Recognition, Local Processing, and Counter Tracking},
  author={Serval, Thomas}, year={2026},
  eprint={2610.20633}, archivePrefix={arXiv},
  url={https://arxiv.org/abs/2610.20633}
}

@misc{mouseli2026computation,
  title={Computation, Not Memory: Chain-of-Thought and State Tracking in {LLM} Agents},
  author={Mouseli, Pedram and Moayedi, Massieh}, year={2026},
  eprint={2610.25760}, archivePrefix={arXiv},
  url={https://arxiv.org/abs/2610.25760}
}

@inproceedings{sclar2024quantifying,
  title={Quantifying Language Models' Sensitivity to Spurious Features in Prompt Design or: How {I} Learned to Start Worrying About Prompt Formatting},
  author={Sclar, Melanie and Choi, Yejin and Tsvetkov, Yulia and Suhr, Alane},
  booktitle={International Conference on Learning Representations},
  year={2024},
  url={https://arxiv.org/abs/2310.11324}
}

@article{liu2024lost,
  title={Lost in the Middle: How Language Models Use Long Contexts},
  author={Liu, Nelson F. and Lin, Kevin and Hewitt, John and Paranjape, Ashwin and Bevilacqua, Michele and Petroni, Fabio and Liang, Percy},
  journal={Transactions of the Association for Computational Linguistics},
  volume={12},
  pages={157--173},
  year={2024},
  url={https://aclanthology.org/2024.tacl-1.9/}
}

@inproceedings{liu2023geval,
  title={{G-Eval}: {NLG} Evaluation using {GPT-4} with Better Human Alignment},
  author={Liu, Yang and Iter, Dan and Xu, Yichong and Wang, Shuohang and Xu, Ruochen and Zhu, Chenguang},
  booktitle={Proceedings of the 2023 Conference on Empirical Methods in Natural Language Processing},
  year={2023},
  url={https://aclanthology.org/2023.emnlp-main.153/}
}

@inproceedings{zheng2023judging,
  title={Judging {LLM}-as-a-Judge with {MT-Bench} and {Chatbot Arena}},
  author={Zheng, Lianmin and Chiang, Wei-Lin and Sheng, Ying and Zhuang, Siyuan and Wu, Zhanghao and Zhuang, Yonghao and Lin, Zi and Li, Zhuohan and Li, Dacheng and Xing, Eric P. and Zhang, Hao and Gonzalez, Joseph E. and Stoica, Ion},
  booktitle={Advances in Neural Information Processing Systems 36 (Datasets and Benchmarks Track)},
  year={2023}
}

@inproceedings{lightman2023lets,
  title={Let's Verify Step by Step},
  author={Lightman, Hunter and Kosaraju, Vineet and Burda, Yura and Edwards, Harri and Baker, Bowen and Lee, Teddy and Leike, Jan and Schulman, John and Sutskever, Ilya and Cobbe, Karl},
  booktitle={International Conference on Learning Representations},
  year={2024}
}

@misc{zhou2023instruction,
  title={Instruction-Following Evaluation for Large Language Models},
  author={Zhou, Jeffrey and Lu, Tianjian and Mishra, Swaroop and Brahma, Siddhartha and Basu, Sujoy and Luan, Yi and Zhou, Denny and Hou, Le},
  year={2023}, eprint={2311.07911}, archivePrefix={arXiv},
  url={https://arxiv.org/abs/2311.07911}
}

@inproceedings{valmeekam2023planning,
  title={On the Planning Abilities of Large Language Models: A Critical Investigation},
  author={Valmeekam, Karthik and Marquez, Matthew and Sreedharan, Sarath and Kambhampati, Subbarao},
  booktitle={Advances in Neural Information Processing Systems}, year={2023},
  url={https://arxiv.org/abs/2305.15771}
}

@inproceedings{huang2024selfcorrect,
  title={Large Language Models Cannot Self-Correct Reasoning Yet},
  author={Huang, Jie and Chen, Xinyun and Mishra, Swaroop and Zheng, Huaixiu Steven and Yu, Adams Wei and Song, Xinying and Zhou, Denny},
  booktitle={International Conference on Learning Representations}, year={2024},
  url={https://openreview.net/forum?id=IkmD3fKBPQ}
}

@inproceedings{laban2025lost,
  title={{LLMs} Get Lost In Multi-Turn Conversation},
  author={Laban, Philippe and Hayashi, Hiroaki and Zhou, Yingbo and Neville, Jennifer},
  booktitle={International Conference on Learning Representations},
  year={2026}
}

@inproceedings{hsieh2024ruler,
  title={{RULER}: What's the Real Context Size of Your Long-Context Language Models?},
  author={Hsieh, Cheng-Ping and Sun, Simeng and Kriman, Samuel and Acharya, Shantanu and Rekesh, Dima and Jia, Fei and Zhang, Yang and Ginsburg, Boris},
  booktitle={Conference on Language Modeling}, year={2024},
  url={https://arxiv.org/abs/2404.06654}
}

@inproceedings{dziri2023faith,
  title={Faith and Fate: Limits of Transformers on Compositionality},
  author={Dziri, Nouha and Lu, Ximing and Sclar, Melanie and Li, Xiang Lorraine and Jiang, Liwei and Lin, Bill Yuchen and West, Peter and Bhagavatula, Chandra and Le Bras, Ronan and Hwang, Jena D. and Sanyal, Soumya and Welleck, Sean and Ren, Xiang and Ettinger, Allyson and Harchaoui, Zaid and Choi, Yejin},
  booktitle={Advances in Neural Information Processing Systems}, year={2023},
  url={https://arxiv.org/abs/2305.18654}
}

@inproceedings{yao2023react,
  title={{ReAct}: Synergizing Reasoning and Acting in Language Models},
  author={Yao, Shunyu and Zhao, Jeffrey and Yu, Dian and Du, Nan and Shafran, Izhak and Narasimhan, Karthik and Cao, Yuan},
  booktitle={International Conference on Learning Representations}, year={2023},
  url={https://arxiv.org/abs/2210.03629}
}

@inproceedings{zhou2024webarena,
  title={{WebArena}: A Realistic Web Environment for Building Autonomous Agents},
  author={Zhou, Shuyan and Xu, Frank F. and Zhu, Hao and Zhou, Xuhui and Lo, Robert and Sridhar, Abishek and Cheng, Xianyi and Ou, Tianyue and Bisk, Yonatan and Fried, Daniel and Alon, Uri and Neubig, Graham},
  booktitle={International Conference on Learning Representations}, year={2024},
  url={https://arxiv.org/abs/2307.13854}
}

@inproceedings{li2025statetracking,
  title={{(How)} Do Language Models Track State?},
  author={Li, Belinda Z. and Guo, Zifan Carl and Andreas, Jacob},
  booktitle={Proceedings of the 42nd International Conference on Machine Learning},
  series={Proceedings of Machine Learning Research}, volume={267},
  pages={34429--34452}, year={2025},
  url={https://proceedings.mlr.press/v267/li25r.html}
}

@misc{belcak2025small,
  title={Small Language Models are the Future of Agentic {AI}},
  author={Belcak, Peter and Heinrich, Greg and Diao, Shizhe and Fu, Yonggan and Dong, Xin and Muralidharan, Saurav and Lin, Yingyan Celine and Molchanov, Pavlo},
  year={2025}, eprint={2506.02153}, archivePrefix={arXiv},
  url={https://arxiv.org/abs/2506.02153}
}

@misc{chhikara2025mem0,
  title={{Mem0}: Building Production-Ready {AI} Agents with Scalable Long-Term Memory},
  author={Chhikara, Prateek and Khant, Dev and Aryan, Saket and Singh, Taranjeet and Yadav, Deshraj},
  year={2025}, eprint={2504.19413}, archivePrefix={arXiv},
  url={https://arxiv.org/abs/2504.19413}
}

@inproceedings{wu2025longmemeval,
  title={{LongMemEval}: Benchmarking Chat Assistants on Long-Term Interactive Memory},
  author={Wu, Di and Wang, Hongwei and Yu, Wenhao and Zhang, Yuwei and Chang, Kai-Wei and Yu, Dong},
  booktitle={International Conference on Learning Representations}, year={2025},
  url={https://arxiv.org/abs/2410.10813}
}

@inproceedings{hu2026memoryagentbench,
  title={Evaluating Memory in {LLM} Agents via Incremental Multi-Turn Interactions},
  author={Hu, Yuanzhe and Wang, Yu and McAuley, Julian},
  booktitle={International Conference on Learning Representations}, year={2026},
  url={https://arxiv.org/abs/2507.05257}
}

@misc{zhang2026lightmem,
  title={Lightweight {LLM} Agent Memory with Small Language Models},
  author={Zhang, Jiaquan and Zhang, Chaoning and Chen, Shuxu and Huang, Zhenzhen and Zheng, Pengcheng and Wang, Zhicheng and Guo, Ping and Mo, Fan and Bae, Sung-Ho and Zou, Jie and Wei, Jiwei and Yang, Yang},
  year={2026}, eprint={2604.07798}, archivePrefix={arXiv},
  url={https://arxiv.org/abs/2604.07798}
}

@inproceedings{zhong2024memorybank,
  title={{MemoryBank}: Enhancing Large Language Models with Long-Term Memory},
  author={Zhong, Wanjun and Guo, Lianghong and Gao, Qiqi and Ye, He and Wang, Yanlin},
  booktitle={Proceedings of the AAAI Conference on Artificial Intelligence},
  volume={38}, pages={19724--19731}, year={2024},
  doi={10.1609/aaai.v38i17.29946},
  url={https://arxiv.org/abs/2305.10250}
}

@misc{yang2025qwen3,
  title={{Qwen3} Technical Report},
  author={Yang, An and Li, Anfeng and Yang, Baosong and Zhang, Beichen and Hui, Binyuan and others},
  year={2025}, eprint={2505.09388}, archivePrefix={arXiv},
  url={https://arxiv.org/abs/2505.09388}
}

@misc{qwen2026qwen35,
  title={{Qwen3.5} Model Cards ({Qwen3.5-2B}, {Qwen3.5-4B})},
  author={{Qwen Team}},
  year={2026},
  howpublished={\url{https://huggingface.co/Qwen/Qwen3.5-4B}},
  url={https://huggingface.co/Qwen/Qwen3.5-4B}
}

@misc{gemma2026gemma4,
  title={{Gemma 4} Technical Report},
  author={{Gemma Team}},
  year={2026}, eprint={2607.02770}, archivePrefix={arXiv},
  url={https://arxiv.org/abs/2607.02770}
}

@inproceedings{kwon2023vllm,
  title={Efficient Memory Management for Large Language Model Serving with {PagedAttention}},
  author={Kwon, Woosuk and Li, Zhuohan and Zhuang, Siyuan and Sheng, Ying and Zheng, Lianmin and Yu, Cody Hao and Gonzalez, Joseph E. and Zhang, Hao and Stoica, Ion},
  booktitle={Proceedings of the 29th Symposium on Operating Systems Principles},
  pages={611--626}, year={2023},
  doi={10.1145/3600006.3613165}
}

@inproceedings{budzianowski2018multiwoz,
  title={{MultiWOZ} -- A Large-Scale Multi-Domain {Wizard-of-Oz} Dataset for Task-Oriented Dialogue Modelling},
  author={Budzianowski, Pawe{\l} and Wen, Tsung-Hsien and Tseng, Bo-Hsiang and Casanueva, I{\~n}igo and Ultes, Stefan and Ramadan, Osman and Ga{\v{s}}i{\'c}, Milica},
  booktitle={Proceedings of the 2018 Conference on Empirical Methods in Natural Language Processing},
  pages={5016--5026}, year={2018},
  doi={10.18653/v1/D18-1547}
}

@inproceedings{wu2019trade,
  title={Transferable Multi-Domain State Generator for Task-Oriented Dialogue Systems},
  author={Wu, Chien-Sheng and Madotto, Andrea and Hosseini-Asl, Ehsan and Xiong, Caiming and Socher, Richard and Fung, Pascale},
  booktitle={Proceedings of the 57th Annual Meeting of the Association for Computational Linguistics},
  pages={808--819}, year={2019},
  doi={10.18653/v1/P19-1078}
}

@inproceedings{kim2023entity,
  title={Entity Tracking in Language Models},
  author={Kim, Najoung and Schuster, Sebastian},
  booktitle={Proceedings of the 61st Annual Meeting of the Association for Computational Linguistics (Volume 1: Long Papers)},
  pages={3835--3855}, year={2023},
  doi={10.18653/v1/2023.acl-long.213}
}

@misc{packer2023memgpt,
  title={{MemGPT}: Towards {LLMs} as Operating Systems},
  author={Packer, Charles and Wooders, Sarah and Lin, Kevin and Fang, Vivian and Patil, Shishir G. and Stoica, Ion and Gonzalez, Joseph E.},
  year={2023}, eprint={2310.08560}, archivePrefix={arXiv},
  url={https://arxiv.org/abs/2310.08560}
}

@inproceedings{park2023generative,
  title={Generative Agents: Interactive Simulacra of Human Behavior},
  author={Park, Joon Sung and O'Brien, Joseph and Cai, Carrie Jun and Morris, Meredith Ringel and Liang, Percy and Bernstein, Michael S.},
  booktitle={Proceedings of the 36th Annual ACM Symposium on User Interface Software and Technology},
  pages={1--22}, year={2023},
  doi={10.1145/3586183.3606763}
}

@inproceedings{tam2024speak,
  title={Let Me Speak Freely? {A} Study on the Impact of Format Restrictions on Large Language Model Performance},
  author={Tam, Zhi Rui and Wu, Cheng-Kuang and Tsai, Yi-Lin and Lin, Chieh-Yen and Lee, Hung-yi and Chen, Yun-Nung},
  booktitle={Proceedings of the 2024 Conference on Empirical Methods in Natural Language Processing: Industry Track},
  pages={1218--1236}, year={2024},
  doi={10.18653/v1/2024.emnlp-industry.91}
}

@misc{willard2023outlines,
  title={Efficient Guided Generation for Large Language Models},
  author={Willard, Brandon T. and Louf, R{\'e}mi},
  year={2023}, eprint={2307.09702}, archivePrefix={arXiv},
  url={https://arxiv.org/abs/2307.09702}
}

@inproceedings{shinn2023reflexion,
  title={Reflexion: Language Agents with Verbal Reinforcement Learning},
  author={Shinn, Noah and Cassano, Federico and Berman, Edward and Gopinath, Ashwin and Narasimhan, Karthik and Yao, Shunyu},
  booktitle={Advances in Neural Information Processing Systems}, year={2023},
  url={https://arxiv.org/abs/2303.11366}
}

@inproceedings{madaan2023selfrefine,
  title={{Self-Refine}: Iterative Refinement with Self-Feedback},
  author={Madaan, Aman and Tandon, Niket and Gupta, Prakhar and Hallinan, Skyler and Gao, Luyu and others},
  booktitle={Advances in Neural Information Processing Systems}, year={2023},
  url={https://arxiv.org/abs/2303.17651}
}

@inproceedings{wang2023nlgraph,
  title={Can Language Models Solve Graph Problems in Natural Language?},
  author={Wang, Heng and Feng, Shangbin and He, Tianxing and Tan, Zhaoxuan and Han, Xiaochuang and Tsvetkov, Yulia},
  booktitle={Advances in Neural Information Processing Systems}, year={2023},
  url={https://arxiv.org/abs/2305.10037}
}

@inproceedings{fatemi2024talk,
  title={Talk like a Graph: Encoding Graphs for Large Language Models},
  author={Fatemi, Bahare and Halcrow, Jonathan and Perozzi, Bryan},
  booktitle={International Conference on Learning Representations}, year={2024},
  url={https://arxiv.org/abs/2310.04560}
}

@inproceedings{wei2022cot,
  title={Chain-of-Thought Prompting Elicits Reasoning in Large Language Models},
  author={Wei, Jason and Wang, Xuezhi and Schuurmans, Dale and Bosma, Maarten and Ichter, Brian and Xia, Fei and Chi, Ed and Le, Quoc and Zhou, Denny},
  booktitle={Advances in Neural Information Processing Systems}, year={2022},
  url={https://arxiv.org/abs/2201.11903}
}

@inproceedings{wang2024fair,
  title={Large Language Models are not Fair Evaluators},
  author={Wang, Peiyi and Li, Lei and Chen, Liang and Cai, Zefan and Zhu, Dawei and others},
  booktitle={Proceedings of the 62nd Annual Meeting of the Association for Computational Linguistics (Volume 1: Long Papers)},
  year={2024},
  url={https://arxiv.org/abs/2305.17926}
}

@inproceedings{liu2024agentbench,
  title={{AgentBench}: Evaluating {LLMs} as Agents},
  author={Liu, Xiao and Yu, Hao and Zhang, Hanchen and Xu, Yifan and Lei, Xuanyu and others},
  booktitle={International Conference on Learning Representations}, year={2024},
  url={https://arxiv.org/abs/2308.03688}
}

@book{efron1993bootstrap,
  title={An Introduction to the Bootstrap},
  author={Efron, Bradley and Tibshirani, Robert J.},
  publisher={Chapman \& Hall}, address={New York},
  year={1993}
}

@article{einstein1990prospective,
  title={Normal Aging and Prospective Memory},
  author={Einstein, Gilles O. and McDaniel, Mark A.},
  journal={Journal of Experimental Psychology: Learning, Memory, and Cognition},
  volume={16}, number={4}, pages={717--726}, year={1990},
  doi={10.1037/0278-7393.16.4.717}
}

@article{mcdaniel2000multiprocess,
  title={Strategic and Automatic Processes in Prospective Memory Retrieval: A Multiprocess Framework},
  author={McDaniel, Mark A. and Einstein, Gilles O.},
  journal={Applied Cognitive Psychology},
  volume={14}, number={7}, pages={S127--S144}, year={2000},
  doi={10.1002/acp.775}
}

\clearpage
\appendix
These appendices hold only the material that the main text points to. Per-cell outcomes, per-arm judge ratings, AQA-Bench metrics for every arm, token statistics, and further diagnostics are in the released data.

\section{Task and implementation}\label{app:setup}

\subsection{Traversal rules}\label{sec:traversal}

\begin{figure}[!htbp]
\centering\includegraphics[width=\linewidth]{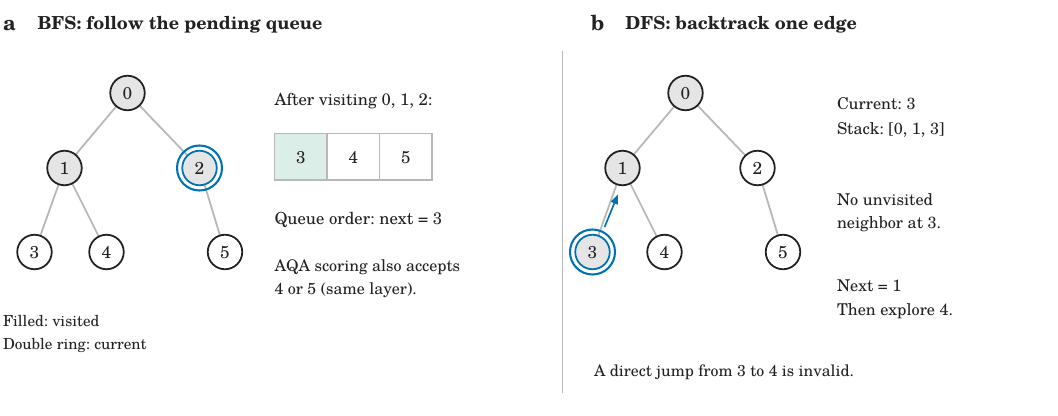}
\caption{Constructed traversal example on a six-node tree. (a) The next BFS node can be a queued node that is not adjacent to the current node. (b) DFS must return from the leaf to its parent before exploring the sibling. The full tree is drawn for explanation; the model never sees it.}
\label{fig:task-mechanics}
\end{figure}

Figure~\ref{fig:task-mechanics} shows the two traversal rules on a constructed six-node tree. In BFS, the next node comes from the pending queue and need not be adjacent to the current node; the AQA-Bench scoring rule also accepts any other node of the current frontier layer. In DFS, the model must return one edge to the parent when the current node has no unvisited neighbor.

\subsection{Implementation details}\label{sec:impl}

\paragraph{Serving and decoding.} Each model is served with vLLM on one H100 NVL. BFS without a supplied queue and DFS with a supplied stack run 16 concurrent trajectories; BFS with a supplied queue, DFS without a supplied stack, and the other experimental families run 64. Within each task-configuration setting, concurrency is the same for all reminder conditions and history policies. Every request sends temperature 0, presence penalty 0, top-$p$ 0.95, top-$k$ 20, and seed 1729. At temperature 0 vLLM decodes greedily, so the top-$p$ and top-$k$ values have no effect. Thinking is enabled with a 2,048-token thinking budget, a 4,096-token output limit, and a 32,768-token serving context. Saved memory objects are limited to 1,024 tokens. Reminders and saved memory consume input and output tokens, so equal decoding settings do not mean equal token use.

\paragraph{Episodes and scoring.} Retries can push the number of model requests beyond the accepted-action limit. When the checker keeps a terminal failure marker, the marker stays in the node history $L$ and receives no prefix credit. Malformed outputs and invalid-action attempts are recorded separately. Request-weighted rates give longer episodes more weight. For BFS, the AQA rule accepts any node in the current frontier layer.

\paragraph{Intervals.} The PSR/SSR intervals are 95\% percentile intervals from 4,000 bootstrap resamples (seed 20261002), computed separately for each of the four task-configuration settings. We resample graphs within each task-difficulty stratum, and each resampled graph keeps all of its model and history-policy observations.

\paragraph{Judge.} The equally weighted mean of the four rating dimensions is used only as a summary. Repeat agreement and the comparison with executable outcomes are in Appendix~\ref{sec:judge-reliability}.

\subsection{Data labels}\label{sec:labels}

The released files keep the labels used when the runs were made. The external-state runs were organized in two sources that pair the tasks differently from the configurations of \S\ref{sec:representations}: source A holds BFS in configuration A and DFS in configuration B, and source B holds BFS in configuration B and DFS in configuration A. Some files also use older condition names: \texttt{recency\_repeat} is PSR, \texttt{registry} is SSR, \texttt{srvc} is VI, and \texttt{raw\_anchor} and \texttt{oracle\_anchor} are the RAW and oracle controls. A crosswalk file in the release lists every mapping, and the summary tables carry a \texttt{paper\_configuration} column.

\section{Outcomes}\label{app:outcomes}

\subsection{AQA-Bench coverage metrics}\label{sec:outcomes}

Besides the accuracy ACC (our correct-prefix score $P$), AQA-Bench reports two coverage metrics: $G_{\min}$, one minus node coverage, and $G_{\mathrm{sum}}$, the sum of $G_{\min}$ over steps. Lower is better for both. $G_{\mathrm{sum}}$ also falls when an episode ends early, so the two should be read together. Teacher guiding is off in every run. Table~\ref{tab:aqa} gives both metrics for the external-state conditions; values for every arm are in the released data.

\begin{table}[!htbp]
\centering\small
\begin{tabular}{llrrrr}
\toprule
& & \multicolumn{2}{c}{BFS} & \multicolumn{2}{c}{DFS}\\\cmidrule(lr){3-4}\cmidrule(l){5-6}
Config. & Condition & $G_{\min}$ & $G_{\mathrm{sum}}$ & $G_{\min}$ & $G_{\mathrm{sum}}$\\
\midrule
A & RAW & 0.505 & 14.13 & 0.328 & 7.32\\
A & PSR & 0.346 & 12.42 & 0.180 & 5.60\\
A & SSR & 0.346 & 12.80 & 0.196 & 5.52\\
A & VI & 0.422 & 13.40 & 0.222 & 5.82\\
B & RAW & 0.511 & 14.12 & 0.343 & 7.23\\
B & PSR & 0.118 & 7.93 & 0.081 & 6.50\\
B & SSR & 0.102 & 7.81 & 0.060 & 6.20\\
B & VI & 0.131 & 7.99 & 0.093 & 5.88\\
\bottomrule
\end{tabular}
\caption{AQA-Bench coverage metrics for the external-state conditions (lower is better). Each entry is a mean over 3,200 episodes, pooled over models, difficulties, and history policies.}
\label{tab:aqa}
\end{table}

\subsection{Partial progress by difficulty}\label{sec:partial}

\begin{figure}[!htbp]
\centering\includegraphics[width=\linewidth]{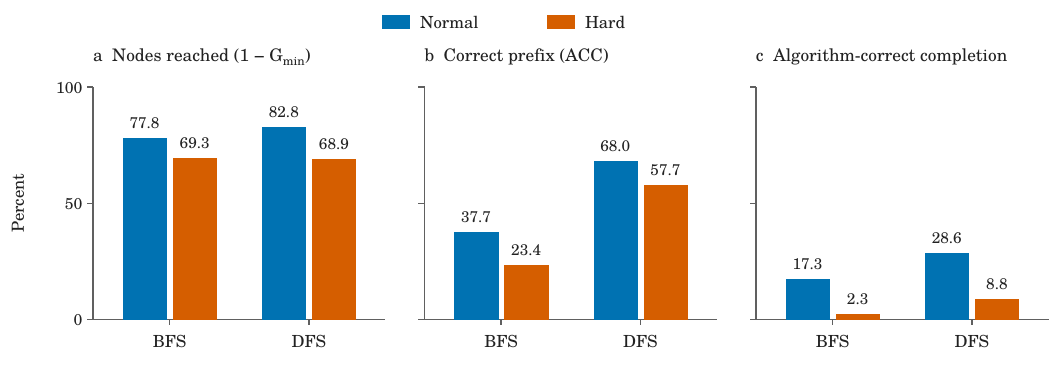}
\caption{Partial progress and exact success with fixed fields and memory only. Each bar is 800 episodes across four models. Panels (a) and (b) average per-episode fractions; panel (c) gives the percentage of episodes with complete coverage and a perfect AQA prefix.}
\label{fig:metric-stress}
\end{figure}

With fixed fields and memory only, BFS correctness falls from 17.25\% on normal graphs to 2.25\% on hard graphs, while mean distinct-node coverage stays at 77.81\% and 69.28\%. DFS shows the same pattern (Figure~\ref{fig:metric-stress}).

\section{LLM judge}\label{app:judge}

\subsection{Reliability and validity}\label{sec:judge-reliability}

Each of the five judge campaigns judged a seeded random 10\% of its items a second time: 1,089 repeat judgments, of which 1,088 form pairs. Table~\ref{tab:reliability} reports exact agreement in percent (quadratic weighted $\kappa$ in parentheses) for the 960 primary pairs only. The feedback-only campaign also judged the excluded memory protocol; its seeded draw gave 129 primary and 127 excluded-protocol items. To balance them at 128 each, we left out the last primary item drawn and added the next excluded-protocol item in the same draw order, without reference to the scores. The excluded-protocol pairs are not in Table~\ref{tab:reliability}; the release gives them, the repeat judgments, and mean absolute differences.

\begin{table}[!htbp]
\centering\scriptsize\setlength{\tabcolsep}{3pt}
\begin{tabular}{p{.26\linewidth}rrrrrrr}
\toprule
Campaign & Judged & Pairs & State & Action & History & Response & Label\\
\midrule
External state, source A & 2560 & 256 & 87.9 (0.97) & 88.7 (0.97) & 85.2 (0.96) & 83.2 (0.94) & 81.6\\
External state, source B; unconstrained memory & 3200 & 320 & 88.4 (0.97) & 89.1 (0.97) & 85.0 (0.96) & 84.7 (0.95) & 85.0\\
Free/fixed memory & 1280 & 128 & 86.7 (0.95) & 85.2 (0.96) & 82.8 (0.95) & 82.0 (0.93) & 90.6\\
Feedback-only controls & 1280 & 128 & 90.6 (0.98) & 85.9 (0.97) & 86.7 (0.97) & 91.4 (0.98) & 91.4\\
Observation-repeated controls & 1280 & 128 & 93.0 (0.99) & 93.0 (0.99) & 94.5 (0.99) & 91.4 (0.98) & 93.0\\
\bottomrule
\end{tabular}
\caption{Repeat agreement of the judge by campaign: exact agreement in percent, with quadratic weighted $\kappa$ in parentheses.}
\label{tab:reliability}
\end{table}
Judge ratings also follow the executable outcomes. Table~\ref{tab:spearman} gives Spearman correlations over all 9,600 judged episodes between each rating and the correct-prefix score $P$ (AQA-Bench ACC), algorithm-correct completion $S$, and completion $C$. The correlations show that the ratings and the executable checks rank episodes similarly; they do not validate the judge's reading of individual traces.

\begin{table}[!htbp]
\centering\small
\begin{tabular}{lrrr}
\toprule
Rating & $P$ & $S$ & $C$\\
\midrule
State tracking & 0.66 & 0.72 & 0.72\\
Algorithm/action coherence & 0.75 & 0.76 & 0.75\\
History and feedback use & 0.69 & 0.74 & 0.82\\
Visible response quality & 0.70 & 0.71 & 0.79\\
Mean of four ratings & 0.72 & 0.74 & 0.81\\
\bottomrule
\end{tabular}
\caption{Spearman correlation between judge ratings and executable outcomes over 9,600 judged episodes.}
\label{tab:spearman}
\end{table}
\subsection{Ratings by condition}\label{sec:judge-ratings}

\begin{figure}[!htbp]
\centering\includegraphics[width=\linewidth]{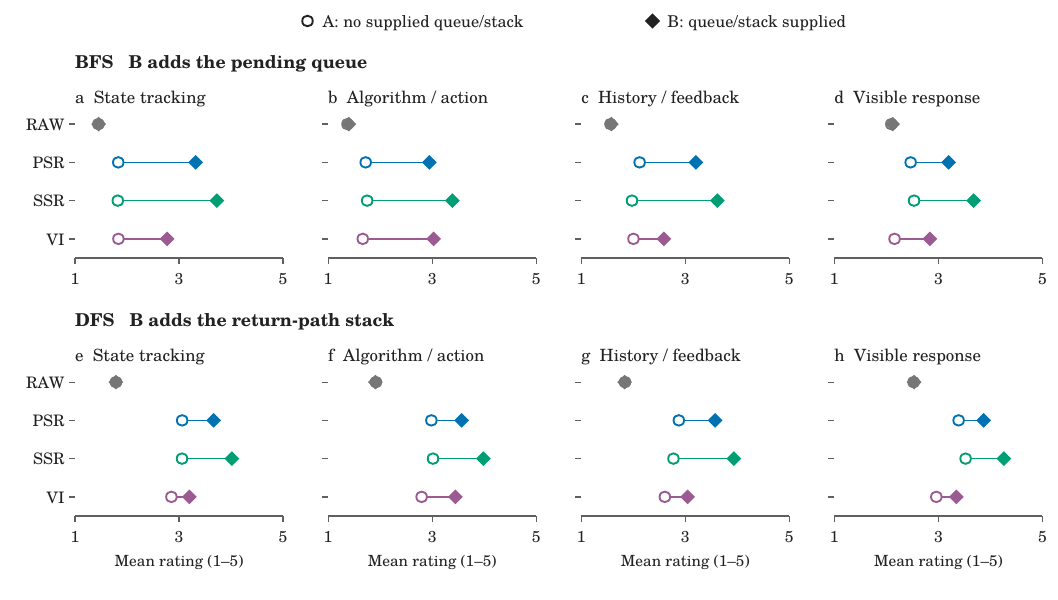}
\caption{Judge ratings are higher in every dimension when the queue or stack is supplied; RAW, which gets no reminder, is unchanged. Open circles: configuration A (current node and visited set); filled diamonds: configuration B (adds the BFS queue, upper row, or the DFS stack, lower row). Lines join means for the same condition and task. Each point is 320 matched judged episodes.}
\label{fig:judge}
\end{figure}

Figure~\ref{fig:judge} shows the four judge ratings for the external-state conditions; Table~\ref{tab:task-results} gives the executable outcomes for the same conditions.

\subsection{Failure labels and inconsistencies}\label{sec:judge-warnings}

The judge labels state loss as the dominant failure in 1,159 of 2,560 configuration-A traces and 690 of 2,560 configuration-B traces; mixed failures account for 968 and 736. In free/fixed memory, state loss is dominant in 584 of 1,280 traces and mixed failures in 429. In the unconstrained-memory sample, feedback ignored is the dominant label in 288 of 640 traces. A single dominant label compresses co-occurring errors; the judge comments keep that detail.

Across 9,600 primary judgments, 77 assign a first failure turn alongside the dominant label none, and nine assign another failure label without a failure turn. All 86 are retained in primary summaries. Recomputing all 60 task-arm groups after excluding them yields a maximum absolute change of 0.1194 rating units across the four dimensions. The corresponding warning-free denominators differ by group, so this is a sensitivity check, not a balanced replacement sample or human adjudication. The records and both sets of means are in the released data.

\section{Model-written memory}\label{app:memory}

\subsection{Unconstrained model memory}\label{sec:unconstrained}

Without the decoder-constrained envelope, the model must produce the whole response format itself. This variant averages 3.08 answer-format errors per episode with dialogue and 4.58 without. Its algorithm-correct completion is 0.13\% with dialogue and 0.19\% with memory only for BFS, and 12.69\% and 1.00\% for DFS (1,600 episodes per entry). The comparison with the constrained envelope also changes the instructions, so it does not isolate a decoding effect; the free/fixed comparison in \S\ref{sec:r3} holds the envelope constant.

\subsection{Sensitivity to the history instruction}\label{sec:instruction}

This diagnostic pairs the primary memory records with 12,800 excluded records whose retained-history instruction denied access to the history that was actually delivered. The neutral instruction removes that contradiction and is shared by both history policies. The compared graph IDs and declared execution settings match. Each row of Table~\ref{tab:switch} pairs 1,600 episodes. Reference and neutral columns show algorithm-correct completion in percent; gained and lost are counts, and switched is the percentage changing outcome. These excluded records are not added to the 96,000 primary episodes.

\begin{table}[!htbp]
\centering\small
\begin{tabular}{llrrrrr}
\toprule
Memory/context & Task & Reference & Neutral & Gained & Lost & Switched\\
\midrule
Fixed History & BFS & 25.94 & 25.75 & 147 & 150 & 18.56\\
Fixed History & DFS & 60.50 & 60.88 & 212 & 206 & 26.13\\
Fixed Memory Only & BFS & 9.25 & 9.75 & 98 & 90 & 11.75\\
Fixed Memory Only & DFS & 18.56 & 18.69 & 157 & 155 & 19.50\\
Free History & BFS & 22.81 & 24.75 & 175 & 144 & 19.94\\
Free History & DFS & 55.94 & 56.19 & 245 & 241 & 30.38\\
Free Memory Only & BFS & 6.06 & 8.25 & 108 & 73 & 11.31\\
Free Memory Only & DFS & 12.50 & 17.25 & 169 & 93 & 16.38\\
\bottomrule
\end{tabular}
\caption{Algorithm-correct completion under the excluded (reference) and neutral history instructions. Reference and neutral are percentages; gained and lost are episode counts; switched is the percentage of pairs whose outcome changes.}
\label{tab:switch}
\end{table}
In all 32 comparisons, the declared prompt and protocol differ only in the history-access paragraph. There is no repeated identical-prompt control, so the switched cases cannot all be attributed to that wording change. Nearly unchanged aggregate success can coexist with many changed individual outcomes: in free-memory DFS with history, 30.38\% of pairs switch outcome while correctness changes by 0.25 points.

\subsection{Action diagnostics}\label{sec:actions}

The diagnostics in Table~\ref{tab:actions} cover the 12,800 history-neutral free/fixed memory episodes. The Errors column counts episodes with any BFS revisit or any premature DFS retreat. Repeat counts repeated invalid-action transitions; at risk counts transitions following an invalid action, so these two columns use requests rather than episodes as the unit.

\begin{table}[!htbp]
\centering\scriptsize\setlength{\tabcolsep}{3pt}
\begin{tabular}{llrrrrr}
\toprule
Memory/context & Task & Episodes & Requests & Errors & Repeat & At risk\\
\midrule
Fixed History & BFS & 1600 & 36075 & 1032 & 10 & 58\\
Fixed History & DFS & 1600 & 28077 & 156 & 703 & 2079\\
Fixed Memory Only & BFS & 1600 & 37225 & 1402 & 0 & 0\\
Fixed Memory Only & DFS & 1600 & 26406 & 496 & 2775 & 3803\\
Free History & BFS & 1600 & 36646 & 1097 & 25 & 111\\
Free History & DFS & 1600 & 30113 & 265 & 393 & 1780\\
Free Memory Only & BFS & 1600 & 37657 & 1452 & 8 & 44\\
Free Memory Only & DFS & 1600 & 32506 & 897 & 1603 & 2627\\
\bottomrule
\end{tabular}
\caption{Action diagnostics for free and fixed memory. Errors: episodes with any BFS revisit or premature DFS retreat. Repeat and at risk count requests.}
\label{tab:actions}
\end{table}
Memory-only inputs never exceed 903 tokens with free fields or 666 with fixed fields; the system instruction and current observation remain present. Across all free/fixed-memory records, only 24 of 264,705 requests have 16,384 or more input tokens, so context length does not explain the memory-only failures.

\section{History and verification}\label{app:history}

\subsection{Reasoning under each history policy}\label{sec:reasoning-history}

Table~\ref{tab:reasoning} gives, for Gemma in configuration B, the share of requests from the third onward with no captured reasoning, and the share of all requests with a correct next step, split by whether reasoning was produced. Requests without reasoning contain only the short answer (at most seven generated tokens in the SSR BFS runs), so the reasoning was not generated, as opposed to not recorded. RAW behaves the same under both policies because it has no reminders to clear; about 92\% of its BFS requests and 85\% of its DFS requests have no reasoning. The backtracking rates in \S\ref{sec:r2} count requests up to the first departure from the DFS rule. A released script recomputes these values. The comparison between policies is matched, but the link between missing reasoning and errors within a policy is observational.

\begin{table}[!htbp]
\centering\small
\begin{tabular}{lllrrr}
\toprule
& & & No reasoning, & \multicolumn{2}{c}{Correct next step}\\
Task & Condition & Old reminders & request 3 onward & with reasoning & without\\
\midrule
BFS & PSR & Clear & 0.4 & 98.8 & 92.0\\
BFS & PSR & Retain & 93.6 & 99.4 & 67.2\\
BFS & SSR & Clear & 0.0 & 100.0 & 100.0\\
BFS & SSR & Retain & 98.0 & 99.7 & 77.3\\
DFS & PSR & Clear & 13.2 & 99.5 & 98.9\\
DFS & PSR & Retain & 93.0 & 96.5 & 95.5\\
DFS & SSR & Clear & 5.3 & 98.8 & 96.8\\
DFS & SSR & Retain & 97.6 & 98.9 & 95.0\\
\bottomrule
\end{tabular}
\caption{Gemma in configuration B: requests without captured reasoning and correct next steps, in percent.}
\label{tab:reasoning}
\end{table}
With reminders cleared, few requests lack reasoning (25 for PSR and one for SSR in BFS), so those two rates rest on small counts. VI differs: because it asks for a state report, Gemma keeps reasoning on most BFS turns, and most of its first errors are revisits.

\subsection{Timing of verification}\label{sec:vi-timing}

\begin{figure}[!htbp]
\centering\includegraphics[width=\linewidth]{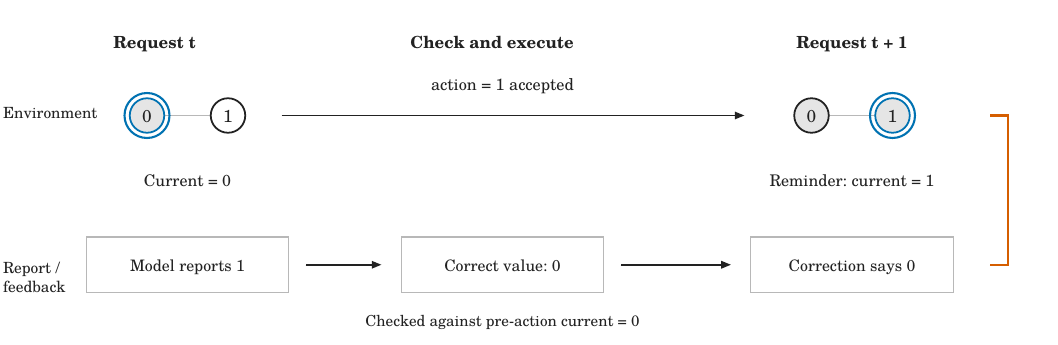}
\caption{Constructed example of the VI timing described in \S\ref{sec:r4}. The orange bracket marks the correction and the reminder that arrive together at request $t+1$. Only the current-node field is shown.}
\label{fig:vi-timing}
\end{figure}

Figure~\ref{fig:vi-timing} shows how the delayed correction meets the next reminder.

The audit compares the corrected current node or visited set with the current \texttt{[STATE]} block in the same served request. A mismatch marks coexisting references to different points in the interaction, not necessarily a false statement about either point. Every VI episode is included. Configuration A supplies neither a BFS queue nor a DFS stack; B supplies them. The counts in Table~\ref{tab:timing} show how often the conflict occurs, not whether it caused a failure.

\begin{table}[!htbp]
\centering\small
\begin{tabular}{llrrr}
\toprule
Configuration & Task & Episodes & At least one conflict & Percent\\
\midrule
A & BFS & 3200 & 2606 & 81.44\\
B & BFS & 3200 & 2177 & 68.03\\
A & DFS & 3200 & 1998 & 62.44\\
B & DFS & 3200 & 2019 & 63.09\\
\bottomrule
\end{tabular}
\caption{VI episodes with at least one conflict between the correction and the current reminder.}
\label{tab:timing}
\end{table}
\section{Case study and application tests}\label{app:cases}

\subsection{An additional case study}\label{sec:extra-case}

\paragraph{A visible explanation in one reply can carry into the next.}
For Qwen3.5-2B on configuration-A BFS-hard problem 71 (retain policy), the first action reaches 18 and leaves 21 pending. At request 2, the PSR run forms the queue $[9,20]$ and picks 9, while the SSR run keeps $[21,9,20]$ and picks 21. The first replies already differ: PSR returns only \(\boxed{18}\), whereas SSR explains its queue before giving the same answer. That explanation stays in the history, and SSR's next reply names 21 as pending from the previous turn. Because the replies differ, this pair cannot separate the effect of the reminder format from the effect of the model's own earlier explanation.

\subsection{From graph failures to application tests}\label{sec:implications}

Table~\ref{tab:implications} maps each failure observed in this study to the state responsibility it suggests testing in applications.

\begin{table}[!htbp]
\centering\footnotesize
\begin{tabular}{@{}>{\raggedright\arraybackslash}p{.27\linewidth}>{\raggedright\arraybackslash}p{.30\linewidth}>{\raggedright\arraybackslash}p{.35\linewidth}@{}}
\toprule
Observed failure & State responsibility to test & Application example \\
\midrule
A correct action comes with a memory update that drops pending nodes.
& Keep outstanding work when replacing the saved record.
& A conversational assistant must retain an unanswered request or open commitment. \\[4pt]
DFS leaves a branch unfinished or returns to the wrong parent.
& Keep the active dependency and the correct return point.
& A workflow agent must resume the right task after a nested subtask. \\[4pt]
A rejected move leaves an unconfirmed location saved as current.
& Reconcile saved progress with what the environment confirmed.
& A browser or tool agent must tell an attempted submission from a successful one. \\[4pt]
A correction about an old state appears next to a newer state.
& Tie feedback to the event and state version it concerns.
& A retry must apply an earlier error message to the right operation. \\
\bottomrule
\end{tabular}
\caption{From graph failures to application tests. The first column summarizes observed graph behavior or the VI protocol; the other columns suggest what to test in applications, which this study does not measure.}
\label{tab:implications}
\end{table}

\end{document}